\documentclass[letterpaper]{article}
\usepackage{aaai2027}
\usepackage[hyphens]{url}
\usepackage{graphicx}
\usepackage{natbib}
\usepackage{caption}
\usepackage{booktabs}
\usepackage{array}
\usepackage{amsmath}
\usepackage{amssymb}
\usepackage{placeins}
\usepackage{flafter}
\newcommand{\model}{\textsc{NeuronSpark-Vision}}

\newcommand{\sigmoid}{\operatorname{sigmoid}}
\newcommand{\softplus}{\operatorname{softplus}}
\newcommand{\numslot}[1]{\textbf{#1}}
\newtheorem{proposition}{Proposition}
\newtheorem{remark}{Remark}
\newtheorem{assumption}{Assumption}

\makeatletter
\renewcommand\section{\@startsection{section}{1}{\z@}%
  {-1.10ex}%
  {0.35ex}%
  {\Large\bfseries\centering}}
\renewcommand\subsection{\@startsection{subsection}{2}{\z@}%
  {-0.90ex}%
  {0.25ex}%
  {\large\bfseries\raggedright}}
\makeatother

\title{\model: Parameter-Matched Spiking Visual Towers for Frozen Multimodal Models}
\author{Zhengzheng Tang\textsuperscript{\rm 1}, Hao Zhu\textsuperscript{\rm 2,3}\corresponding, Zhewei Chen\textsuperscript{\rm 4}, Tao Dajiang\textsuperscript{\rm 5}}
\affiliations{\textsuperscript{\rm 1}Boston University\quad \textsuperscript{\rm 2}CSIRO\quad \textsuperscript{\rm 3}University of New South Wales\\
\textsuperscript{\rm 4}Australian National University\quad \textsuperscript{\rm 5}Beijing Mingcheng Academy\\
zztangbu@bu.edu, allenhaozhu@gmail.com, Zhewei.Chen@anu.edu.au, taodajiang@bjbmca.com}
\copyrighttext{Accepted to the AAAI Conference on Artificial Intelligence (\mbox{AAAI-27}), Main Technical Track.}

\begin{document}

\maketitle
\makeatletter
\raggedbottom
\AddToHookNext{shipout/after}{%
  \global\let\@textbottom\relax
  \global\let\@texttop\relax
}
\@secpenalty=1000
\makeatother

\begin{abstract}
Modern vision-language models rely on dense Transformer visual towers whose execution cost dominates multimodal perception on resource-constrained hardware, yet replacing them is difficult because the frozen language receiver expects a specific ordered-token interface.
We study whether a native spiking recurrent architecture can serve as such a replacement under a controlled boundary in which the receiver, token interface, answer head, and decoding procedure remain fixed and the replacement is constrained to a matched deployed parameter count.
We introduce \model, which combines independent multi-directional selective membrane recurrence, a content-dependent recurrent-frame readout, and a parameter-semantic fitting strategy, together with a path-specific hardware mapping that isolates the exact subset of event operations admitting precomputed add-only execution.
Across five image-oriented benchmarks, the parameter-matched replacement retains \numslot{95.7\%} of the original encoder's mean task quality; bit-exact simulation and a physical FPGA case study document the resulting visual-tower execution boundary.
These results establish the feasibility of parameter-matched native spiking visual-tower replacement on this receiver family and characterize its quality--execution trade-offs.
\end{abstract}

\section{Introduction}

Large vision-language models process every image and video patch through a dense Transformer visual tower before language reasoning, so each visual token incurs the full sequence of matrix and nonlinear operations regardless of its content~\citep{dosovitskiy2021vit,bai2025qwen3vl}.
Spiking neural networks (SNNs) directly target this computational burden through membrane-state updates and thresholded events, offering an execution substrate in which activity can remain sparse~\citep{fang2021plif,yao2023spikedriven}.
We ask whether a native spiking recurrent tower can drop into an otherwise unchanged pretrained multimodal model at matched deployed parameter count while exposing an auditable hardware-execution boundary.
Success would extend spiking computation beyond image classification to controlled multimodal-perception replacement and expose the visual encoder to event-driven software and hardware execution; broad efficient-architecture leadership across other backbones or full-video benchmarks is outside the evaluated scope.

Existing work has not established this controlled image / short-frame-pair replacement under an unchanged pretrained language model.
The problem raises four design challenges rather than proven-in-advance failures of prior methods.
Structured visual evidence should retain complementary spatial and temporal contexts, and sharing recurrent parameters and state across scan orders may limit direction-specific specialization.
Heterogeneous visual tokens may benefit from a readout that can emit and carry different intermediate recurrent states rather than always emitting the final one.
Matrix operators, dense scalars, and sparse neuron parameters have different update geometries and admissible ranges, which motivates a heterogeneous fitting strategy.
Sparse threshold events map to exact add-only hardware operations only where the payload is fixed, so the mapping must be explicit about the arithmetic boundary.
The replacement must address all four challenges while preserving the visual-token interface and parameter budget.

We address these challenges with four aligned designs.
Independent four-direction image and six-direction short-frame-pair banks combine input-conditioned selective recurrence with coordinate-restored fusion so that each scan order owns separate parameters and state.
A predict-before-execute selector chooses each token's emitted recurrent frame and carried membrane state within a globally selected active prefix; this is an adaptive-readout mechanism, not a hard per-token early exit.
Parameter-semantic Muon--Adam--Lion (MAL) optimization assigns matrix, dense, and sparse neuron parameters to compatible updates as an enabling fitting strategy for the proposed heterogeneous spiking tower.
Path-specific hardware mapping applies exact precomputed-product accumulation only to fixed-threshold events and retains dynamic arithmetic elsewhere.
Together, these designs form \model{}, a parameter-matched spiking image / short-frame-pair tower for an otherwise unchanged multimodal model.

We instantiate the design as a 27-block, 384-wide, 576.18M-parameter tower and fit it with a fixed conventional two-stage protocol: 2D representation alignment followed by 3D alignment with a frozen language model.
We evaluate the resulting tower as a controlled component replacement: the claims concern the native spiking architecture, its parameter-semantic optimization, and measured execution, while the fitting protocol remains a fixed implementation choice rather than a proposed training method.
The Stage-2 3D tower is trained and evaluated on the two-frame tubelet interface consumed by our image-VQA benchmarks (ChartQA, AI2D, OCRBench, DocVQA, SQA-IMG); we do not claim long-video reasoning, and the physical-board result is scoped as a same-board implementation case study of the visual-tower path.
Our contributions are:
\begin{itemize}
    \setlength{\itemsep}{0pt}
    \setlength{\parsep}{0pt}
    \setlength{\topsep}{2pt}
    \item \textbf{Controlled replacement problem.} We formulate and evaluate a controlled visual-tower replacement setting in which the multimodal receiver, token interface, answer head, and decoding procedure remain frozen and the replacement is constrained to a matched deployed parameter budget.
    \item \textbf{Integrated architecture.} We develop \model, a native spiking recurrent tower combining direction-specific selective recurrence and content-dependent recurrent-frame readout within a group-level prefix-bounded execution rule. The complete architecture preserves \numslot{95.7\%} of the original tower's mean quality across five image-oriented benchmarks (per-task retention \numslot{92.2\%}--\numslot{98.1\%}).
    \item \textbf{Training and execution realization.} We provide a parameter-semantic fitting strategy that avoids the coordinated degradation observed with uniform Adam and AdamW under the same architecture, and an exact, path-specific hardware realization supported by bit-exact simulation, compute-resource-controlled VHDL analysis, and a scoped FPGA case study.
\end{itemize}

\section{Related Work}

\noindent\textbf{Visual sequence and spiking models.}
Vision Transformers establish patch-token modeling through global self-attention, and multimodal systems such as Qwen3-VL connect the resulting visual sequence to a pretrained language model, making preservation of the ordered visual-token interface a relevant replacement criterion~\citep{dosovitskiy2021vit,bai2025qwen3vl}.
Visual state-space models instead recover multi-axis context through recurrent scan orders and state propagation, while Spikformer, Spike-Driven Transformer, Meta-SpikeFormer, and QKFormer establish trainable high-capacity spiking vision through Transformer-shaped or hierarchical designs~\citep{liu2024vmamba,zhou2023spikformer,yao2023spikedriven,yao2024metaspikeformer,zhou2024qkformer}.
The first route supplies multi-axis organization and the second supplies spiking visual computation, but neither tests whether a parameter-matched recurrent replacement can preserve ordered short-frame-pair tokens for an unchanged language receiver.
\model{} retains that receiver interface under matched decoding while assigning independent state and parameters to every scan order and making each token's executed recurrent depth explicit.

\noindent\looseness=-1 \textbf{Training heterogeneous visual towers.}
Adam and AdamW provide elementwise moment adaptation, Muon orthogonalizes matrix momentum, and Lion supplies momentum-driven sign updates~\citep{kingma2015adam,loshchilov2019adamw,liu2025muon,chen2023lion}, while output, relational, and similarity-preserving distillation provide established supervision for transferring visual decisions and feature geometry~\citep{hinton2015distilling,park2019rkd,tung2019similarity,son2024maskedkd}.
These methods define constituent updates and supervision objectives, but they do not prescribe how matrix operators, dense scalars, and sparse constrained neuron parameters should be updated together inside a native spiking visual tower.
MAL contributes that parameter-semantic assignment, BF16 stochastic rounding, and positive-neuron constraints in our setting, whereas the established distillation objectives remain a fixed fitting interface rather than a claimed training contribution.

\noindent\textbf{Event-driven spiking execution.}
SpinalFlow schedules compressed spike streams, S2N2 pipelines spiking layers on FPGA, and SATO combines temporal scheduling with sparse-workload balancing to reduce idle event-processing resources on reconfigurable hardware~\citep{narayanan2020spinalflow,khodamoradi2021s2n2,liu2022sato}.
These systems establish sparse scheduling antecedents; our narrower concern is the arithmetic boundary of input-conditioned recurrence, where only fixed-threshold events admit exact precomputed-product accumulation and dynamic thresholds retain their original arithmetic.

\section{Method}
\label{sec:method}

\begingroup
\setlength{\abovedisplayskip}{0.22em}
\setlength{\belowdisplayskip}{0.22em}
\setlength{\abovedisplayshortskip}{0.08em}
\setlength{\belowdisplayshortskip}{0.12em}
\setlength{\topsep}{0.15em}
\setlength{\partopsep}{0pt}

\begin{figure*}[!t]
    \centering
    \includegraphics[
        width=0.80\textwidth,
        trim=0 5bp 0 5bp,
        clip
    ]{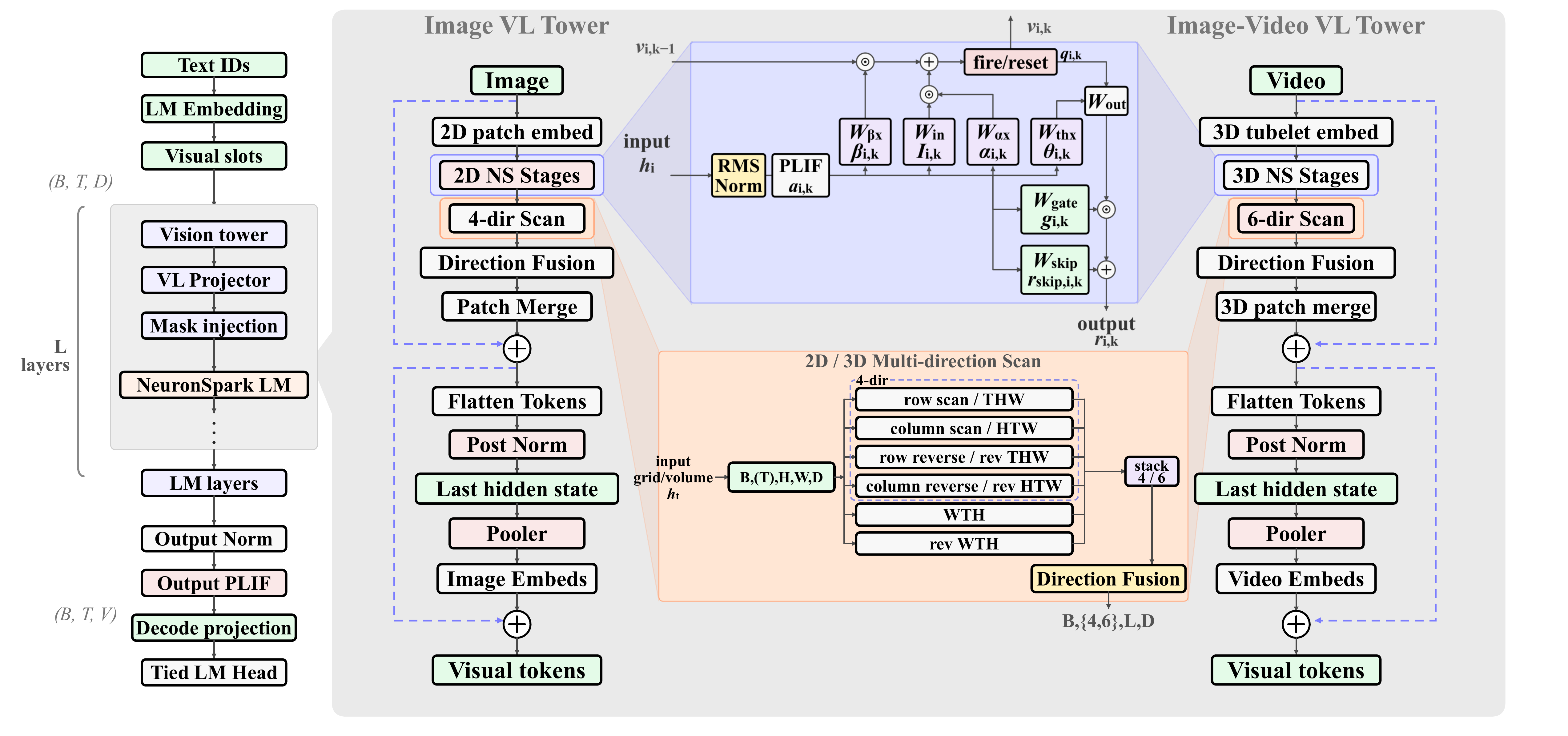}
    \captionsetup{skip=2pt}
    \caption{\textbf{NeuronSpark-Vision architecture and expanded operators.}}
    \label{fig:overview}
    \vspace{-4pt}
\end{figure*}

\noindent\textbf{Problem Setting and Architecture Overview.}
\label{sec:method-overview}
\vspace{-3pt}
Replacing a pretrained visual tower under a frozen receiver raises
four design challenges.
First, sharing recurrent parameters and state across scan orders may
limit direction-specific specialization.
Second, a global recurrent budget cannot vary the recurrent frame
emitted or carried per token.
Third, matrix, dense-scalar, and sparse neuron parameters have
different update geometries and admissible ranges.
Fourth, only fixed-threshold events admit an exact add-only hardware
mapping, while dynamic thresholds retain their original arithmetic.
Simply changing the direction count or global depth adjusts average
capacity or work but does not address all four challenges.
Our method addresses these challenges at three levels.
The visual architecture combines direction-local selective recurrence,
predict-before-execute recurrent-frame readout with selected-state
carry, and independent multi-directional scan banks.
A parameter-semantic Muon--Adam--Lion strategy fits the resulting
heterogeneous parameter groups.
Finally, a path-specific realization maps eligible fixed-threshold
operations to exact event-driven execution without changing the model
function.

\noindent\textbf{Controlled replacement target.}
Let $R$ be the frozen receiver and $E_{\mathrm q}$ the original visual
module.
We replace only $E_{\mathrm q}$ by
$P_{\mathrm n}\!\circ E_{\mathrm n}$, keeping tokenization, prompting,
answer head, decoding, and deployed parameter count matched.
Within this parameter-matched boundary, we seek a direction-local
neuron of the form
\begin{equation}
\begin{aligned}
 \mathbf{v}^-_{i,k,d}
 &=
 \boldsymbol{\beta}(\mathbf{a}_{i,k,d})
 \odot \mathbf{v}_{i,k-1,d}
 +
 \boldsymbol{\alpha}(\mathbf{a}_{i,k,d})
 \odot \mathbf{I}(\mathbf{a}_{i,k,d}),\\
 \mathbf{s}_{i,k,d}
 &=
 \mathbb{1}\!\left[
 \mathbf{v}^-_{i,k,d}>
 \boldsymbol{\theta}(\mathbf{a}_{i,k,d})
 \right],\quad
 \mathbf{o}_{i,k,d}
 =
 \boldsymbol{\theta}(\mathbf{a}_{i,k,d})
 \odot \mathbf{s}_{i,k,d},\\
 \mathbf{v}_{i,k,d}
 &=
 \mathbf{v}^-_{i,k,d}-\mathbf{o}_{i,k,d}.
\end{aligned}
\label{eq:target}
\end{equation}
The target requires
(i) input-conditioned direction-local recurrence that retains the
fixed-parameter member in Proposition~\ref{prop:fixedmember},
(ii) predict-before-execute depth with selected-state carry,
(iii) parameter-semantic updates that preserve heterogeneous parameter
roles, and
(iv) exact event-add mapping only where the payload is fixed.

Figure~\ref{fig:overview} traces the complete architecture from grid
embedding through local mixing, direction-local recurrence,
inverse-scan fusion, and projection into the frozen receiver.
The image and short-frame-pair towers differ only in grid topology,
local mixing, and scan set.
The following subsections first define the recurrence within one bank,
then its recurrent-frame readout and multi-directional composition,
followed by the fitting and hardware realization.

\begin{assumption}[Selected-state sufficiency]
\label{asm:selectedstate}
We assume that
$\mathbf{v}_{i,K_i^*,d}$
sufficiently summarizes direction-local history for token $i+1$
under the evaluated visual-token interface.
This premise applies within one image or short-frame-pair episode and
excludes state carried across unrelated examples.
Table~\ref{tab:absolute} and Figure~\ref{fig:dynamics} test the scoped
consequence through receiver quality and nonuniform selected depth.
\end{assumption}

\begin{assumption}[Four-step depth budget]
\label{asm:kbudget}
We assume that $K_{\max}=4$ suffices for per-token integration on the
evaluated grids.
Table~\ref{tab:kthroughput} varies this budget;
Figure~\ref{fig:dynamics} measures the selected depths.
\end{assumption}

\begin{assumption}[Axis-aligned scan sufficiency]
\label{asm:directions}
We assume that four 2D and six 3D axis-aligned orders cover the
contexts required by the evaluated tasks.
Held-out quality and Supplementary Sec.~C test this scoped adequacy,
not global scan-set optimality.
\end{assumption}

\subsection{Direction-Local Selective Recurrence}
\label{sec:selective-recurrence}

\noindent\textbf{Fixed-parameter PLIF baseline.}
For token $i$, internal step $k$, and direction $d$, a
fixed-parameter PLIF neuron~\citep{fang2021plif} maintains membrane
state through
\begin{equation}
\begin{aligned}
 \bar{\mathbf{v}}^-_{i,k,d}
 &=
 \bar{\boldsymbol{\beta}}_d
 \odot\bar{\mathbf{v}}_{i,k-1,d}
 +(1-\bar{\boldsymbol{\beta}}_d)
 \odot\mathbf{x}_{i,k,d},\\
 \bar{\mathbf{s}}_{i,k,d}
 &=
 \mathbb{1}\!\left[
 \bar{\mathbf{v}}^-_{i,k,d}>
 \bar{\boldsymbol{\theta}}_d
 \right],\quad
 \bar{\mathbf{o}}_{i,k,d}
 =
 \bar{\boldsymbol{\theta}}_d
 \odot\bar{\mathbf{s}}_{i,k,d},\\
 \bar{\mathbf{v}}_{i,k,d}
 &=
 \bar{\mathbf{v}}^-_{i,k,d}
 -
 \bar{\mathbf{o}}_{i,k,d}.
\end{aligned}
\label{eq:plifbaseline}
\end{equation}
Here $\mathbf{x}$ is input current,
$\bar{\mathbf{v}}^-$ and $\bar{\mathbf{v}}$ are pre- and post-event
states,
$\bar{\boldsymbol{\beta}}_d\in(0,1)$ and
$\bar{\boldsymbol{\theta}}_d>0$ are learned per-channel but
input-independent parameters, and $\bar{\mathbf{o}}$ is the
threshold-scaled event used by the forward path.
The hard indicator is differentiated with a sigmoid surrogate while
the forward event and subtractive reset remain exact.
Between threshold events, Eq.~\eqref{eq:plifbaseline} is a diagonal
linear time-invariant (LTI) recurrence with transition
$\operatorname{diag}(\bar{\boldsymbol{\beta}}_d)$.

\noindent\textbf{Subthreshold LTI expressiveness gap.}
Because $\bar{\boldsymbol{\beta}}_d$ and
$\bar{\boldsymbol{\theta}}_d$ do not depend on
$\mathbf{x}_{i,k,d}$, the membrane applies the same retention and
firing boundary to every token within a direction.
Fixed-parameter PLIF therefore inherits the subthreshold LTI
restriction.
Surrounding projections may remain nonlinear, but the neuron itself
cannot preserve one visual pattern, rapidly replace another, or alter
its event boundary according to current content.

\noindent\textbf{Selective membrane recurrence.}
To adapt state evolution while retaining a fixed-parameter member,
the selective SNNBlock uses fixed-PLIF output
$\mathbf{a}_{i,k,d}$ to compute input current, decay, gain, threshold,
gated event readout, and a continuous skip path:
\begin{equation}
\begin{aligned}
    \mathbf{I}_{i,k}
    &=
    \mathbf{W}_{\!I}\mathbf{a}_{i,k},\\
    \boldsymbol{\beta}_{i,k}
    &=
    \sigmoid\!\left(
    \operatorname{clamp}
    (\mathbf{W}_{\!\beta}\mathbf{a}_{i,k})
    \right),\\
    \mathbf{u}_{i,k}
    &=
    \softplus(\mathbf{W}_{\!\alpha}\mathbf{a}_{i,k})
    \odot\mathbf{I}_{i,k},\\
    \boldsymbol{\theta}_{i,k}
    &=
    \theta_{\min}
    +
    |\mathbf{W}_{\!\theta}\mathbf{a}_{i,k}|,\\
    \mathbf{B}_d(\mathbf{a}_{i,k})
    &=
    \mathbf{W}_{\!O}\mathbf{o}_{i,k}
    \odot
    \sigmoid(\mathbf{W}_{\!G}\mathbf{a}_{i,k})
    +
    \mathbf{W}_{\!S}\mathbf{a}_{i,k}.
\end{aligned}
\label{eq:selective}
\end{equation}
Direction indices on banked matrices are omitted for readability,
and the state update follows Eq.~\eqref{eq:target}, whose drive term
$\boldsymbol{\alpha}\odot\mathbf{I}$ is $\mathbf{u}_{i,k}$.
An active channel releases its current threshold, the unreleased
remainder stays in $\mathbf{v}_{i,k}$, and $\mathbf{B}_d$ combines
the sparse event with an input gate and learned skip path.

\begin{proposition}[Fixed-parameter member]
\label{prop:fixedmember}
Setting
$\mathbf{W}_{\!\beta}
 =\mathbf{W}_{\!\alpha}
 =\mathbf{W}_{\!\theta}
 =\mathbf{0}$
gives
$\boldsymbol{\beta}=\tfrac12$,
$\boldsymbol{\alpha}=\log 2$, and
$\boldsymbol{\theta}=\theta_{\min}$
for every token and frame.
For any linear current
$\mathbf{x}=\mathbf{A}\mathbf{a}$, choosing
$\mathbf{W}_{\!I}=(2\log 2)^{-1}\mathbf{A}$
yields
$\boldsymbol{\alpha}\mathbf{I}
 =(1-\boldsymbol{\beta})\mathbf{x}$,
so Eq.~\eqref{eq:target} recovers
Eq.~\eqref{eq:plifbaseline} with
$\bar\beta=\tfrac12$ and
$\bar\theta=\theta_{\min}$;
without a threshold crossing, it further reduces to a diagonal LTI
recurrence.
\end{proposition}

This proves an implemented fixed-parameter member; the bias-free maps
need not span every fixed PLIF parameterization.

\subsection{Recurrent-Frame Readout and Multi-Directional Blocks}
\label{sec:readout-blocks}

Having defined the state evolution within one direction-local bank,
we next specify how internal recurrent frames are selected and how
multiple banks are composed into a complete visual tower.

\noindent\textbf{Token-dependent recurrent-frame readout.}
A global recurrence budget changes average work but cannot assign
distinct emitted recurrent frames to individual tokens.
For layer $\ell$ and content class $c$,
\[
\pi_{\ell,c}(k)
=
\Pr(K^*=k\mid\ell,c)
\]
identifies whether selected depth varies with network location and
input content.
Figure~\ref{fig:dynamics} reports $\pi_{\ell,c}$ together with firing
activity, while Table~\ref{tab:kthroughput} evaluates the joint
quality--throughput effect of changing $K_{\max}$.

Each scan-direction layer composes a selective SNNBlock and spiking
FFN; each sublayer has its own normalization, fixed input PLIF, depth
predictor, output projection, and residual.
For sublayer
$r\in\{\mathrm{blk},\mathrm{ffn}\}$, depth is predicted before
recurrent execution:
\begin{equation}
\begin{aligned}
    \mathbf{p}^r_{i,d}
    &=
    \operatorname{softmax}
    (g^r_d(\mathbf{h}_i)),\\
    k^{r*}_{i,d}
    &=
    1+\arg\max_k
    \mathbf{p}^r_{i,d,k},\\
    K^r_a
    &=
    K_{\max}\ \text{(train)},\qquad
    K^r_a
    =
    \max_{i,d}k^{r*}_{i,d}\ \text{(infer)},\\
    \mathbf{Z}_{r,d}
    &=
    \operatorname{PLIF}^{\mathrm{fix}}_{r,d}
    \!\left(
    \operatorname{Repeat}_{K^r_a}
    (\operatorname{RMSNorm}_r(\mathbf{H}))
    \right),\\
    \mathbf{A}_{r,d}(\mathbf{H})
    &=
    \operatorname{Sel}_{k^{r*}}
    [\mathcal{C}_{r,d}(\mathbf{Z}_{r,d})].
\end{aligned}
\label{eq:dynamick}
\end{equation}
The index $k$ is zero-based, $k\in\{0,\ldots,K_{\max}{-}1\}$, so selected
depths are $1$--$K_{\max}$.
Training evaluates all four candidates by hard-forward,
soft-backward Gumbel selection.
Inference evaluates only the longest selected prefix within the
scheduled group and then gathers each token's chosen frame.
Thus, the selector provides content-dependent recurrent-frame readout
under group-level prefix execution rather than hard per-token early
exit.

The FFN concatenates gate/up projections, makes one fixed-PLIF
traversal, then splits, multiplies, and projects them down.
Both sublayers return to one token-level residual stream:
\begin{equation}
\begin{aligned}
\mathbf{H}_d^{(1)}
&=
\mathbf{H}_d
+
\operatorname{Center}
\left(
\mathbf{W}_{\!o}^{\mathrm{blk}}
\mathbf{A}_{\mathrm{blk},d}(\mathbf{H}_d)
\right),\\
\mathbf{H}'_d
&=
\mathbf{H}_d^{(1)}
+
\operatorname{Center}
\left(
\mathbf{W}_{\!o}^{\mathrm{ffn}}
\mathbf{A}_{\mathrm{ffn},d}
(\mathbf{H}_d^{(1)})
\right).
\end{aligned}
\label{eq:directionlayer}
\end{equation}
Here
$\operatorname{Center}(\mathbf{z})
 =\mathbf{z}-\operatorname{mean}_c(\mathbf{z})$.
Frame expansion remains internal, and the next token starts from the
selected state
$\mathbf{v}^{r,d}_{i,K^{r*}_{i,d}}$,
making Assumption~\ref{asm:selectedstate} operational.

\noindent\textbf{Independent multi-directional scan banks.}
One flattened order cannot preserve every spatial and temporal
neighborhood, yet sharing recurrent parameters and membrane state
across several orders would mix the histories those orders are
intended to separate.
For $G$ coordinate-restored direction outputs
$\mathbf{Y}_{\ell,d}$, we therefore measure mean off-diagonal
similarity
\[
C_\ell
=
\frac{2}{G(G-1)}
\sum_{d<d'}
\operatorname{CKA}
(\mathbf{Y}_{\ell,d},\mathbf{Y}_{\ell,d'})
\]
against tied-direction controls.
Receiver quality and Supplementary Sec.~C test whether distinct banks
preserve useful rather than merely different context.

Scanning latent grid $\mathbf{X}$ in independent orders, restoring
coordinates, and then fusing banks $\mathcal{F}_d$ gives
\begin{equation}
    \mathcal{M}(\mathbf{X})
    =
    \frac{1}{G}
    \sum_{d=1}^{G}
    \mathcal{S}_d^{-1}
    \left(
    \mathcal{F}_d(\mathcal{S}_d(\mathbf{X}))
    \right),
    \qquad
    G=
    \begin{cases}
      4,&\text{2D},\\
      6,&\text{3D}.
    \end{cases}
\label{eq:directional}
\end{equation}
Four row/column orders serve the image tower;
six temporal/height/width-major orders serve the image /
short-frame-pair tower, satisfying
Assumption~\ref{asm:directions}.

\begin{remark}[Direction--depth separation]
\label{rem:axes}
$G$ indexes independent scan-order parameters and membrane states,
whereas $K$ indexes internal recurrent steps within each bank.
Thus, changing $G$ changes represented contexts and parameters,
whereas changing $K$ changes the available recurrent horizon and
work; mean fusion follows inverse-scan alignment.
\end{remark}

\noindent\textbf{Complete image and short-frame-pair towers.}
To compose Eq.~\eqref{eq:directional} into a visual block, let
$q\in\{2,3\}$ denote the grid topology and let $\mathcal{L}_q$ be
channel-last depthwise local mixing over $(H,W)$ or $(T,H,W)$.
For block $\ell$, the implemented forward path is
\begin{equation}
\begin{aligned}
\mathbf{U}_\ell
&=
\mathcal{L}_q
\left(
\mathbf{W}^{\mathrm{in}}_\ell
\operatorname{LN}_{1,\ell}
(\mathbf{X}_\ell)
\right),\\
\widehat{\mathbf{X}}_\ell
&=
\mathbf{X}_\ell
+
\mathbf{W}^{\mathrm{out}}_\ell
\operatorname{LN}_{s,\ell}
\left(
\mathcal{M}_q(\mathbf{U}_\ell)
\right),\\
\mathbf{X}_{\ell+1}
&=
\widehat{\mathbf{X}}_\ell
+
\operatorname{ConvFFN}_\ell
\left(
\operatorname{LN}_{2,\ell}
(\widehat{\mathbf{X}}_\ell)
\right).
\end{aligned}
\label{eq:visualblock}
\end{equation}
Thus, local mixing precedes direction-local recurrence,
inverse-scan fusion precedes the output projection, and both the scan
path and ConvFFN return through distinct residuals.
The image tower starts from a 2D patch embedding, whereas the image /
short-frame-pair tower starts from a 3D tubelet embedding.
Both stack these blocks into stages separated by topology-matched
patch merging.
If $\mathcal{E}_q$ denotes that hierarchy, the receiver interface is
\begin{equation}
\mathbf{Z}_{\mathrm{vis}}
=
P_{\mathrm n}
\left(
\operatorname{Reduce}_{N}
\left[
\operatorname{PostNorm}
\left(
\operatorname{Flatten}
(\mathcal{E}_q(\mathbf{x}))
\right)
\right]
\right),
\label{eq:receiverinterface}
\end{equation}
where $\operatorname{Reduce}_{N}$ produces exactly the $N$ visual
rows required by the prompt and $P_{\mathrm n}$ projects them to the
frozen receiver width.
Only visual-placeholder rows are replaced by
$\mathbf{Z}_{\mathrm{vis}}$;
text-token embeddings, receiver layers, answer head, and decoding
remain unchanged.
This defines the controlled boundary evaluated in
Table~\ref{tab:absolute}.

\noindent\textbf{State boundaries and 2D-to-3D construction.}
Every direction and each block/FFN sublayer owns its membrane state.
The selected state is carried across visual tokens within one
episode, while a reset is issued once before every independent image
or short-frame-pair example so that no state crosses samples.
Stage~1 parameters initialize the image / short-frame-pair tower
deterministically rather than treating 2D and 3D blocks as identical.
For temporal kernel extent $\tau$, each compatible spatial kernel is
repeated over the temporal axis and divided by $\tau$.
Same-shaped tensors and the first four spatial direction banks are
copied exactly, while the two temporal banks are initialized from the
quantized mean of those four banks.
This construction preserves the learned spatial member while adding
temporal pathways before Stage~2.
Supplementary Sec.~C audits strict loading, kernel inflation, bank
transfer, and reset boundaries; the procedure is an initialization
contract rather than a claim that the two-stage fitting recipe is
optimal.

\subsection{Parameter-Semantic Fitting}
\label{sec:mal-method}

The preceding subsections define the visual architecture.
We now describe the fitting strategy used to optimize its
heterogeneous parameter groups under the frozen-receiver objective.

\noindent\textbf{Optimization-stability requirement.}
The tower combines matrix operators, dense scalars, and sparse
constrained neuron parameters whose useful update geometry and
admissible range differ.
Matched Adam-type controls are therefore diagnosed jointly through
token alignment, synaptic effective rank, neuron-parameter variation,
firing-pattern rank, and selected-depth mass rather than loss alone.
Figures~\ref{fig:optimizer}--\ref{fig:optimizer-ablation} test whether
the complete parameter-semantic partition prevents coordinated
collapse.

\noindent\textbf{Parameter-semantic Muon--Adam--Lion optimization.}
To prevent coordinated optimization collapse, MAL treats matrix
operators, dense scalars, and sparse neuron parameters according to
their update geometry and constraints.
The assignment is module-semantic before it is shape-based:
eligible linear, convolutional, banked selective, and projector
matrices use Muon;
normalization, bias, probe, direction-logit, and unsupported tensors
use Adam; fixed-input PLIF thresholds and decay logits use Lion even when bank
dimensions make them matrix-shaped.
With group index
$g\in\{\mathrm M,\mathrm A,\mathrm L\}$,
the corresponding updates use stochastic BF16 rounding and
neuron-specific constraints:
\begin{equation}
\begin{aligned}
\mathbf{u}_t^{\mathrm M}
&=
\mathsf{Muon}_{.95,5}
(\boldsymbol{\nabla}_t),\qquad
\mathbf{u}_t^{\mathrm A}
=
\mathsf{Adam}_{.9,.95}
(\boldsymbol{\nabla}_t),\\
\mathbf{u}_t^{\mathrm L}
&=
\operatorname{sign}
\left(
.9\,\mathbf{m}_{t-1}
+
.1\,\boldsymbol{\nabla}_t
\right),\qquad
\mathbf{m}_t
=
.99\,\mathbf{m}_{t-1}
+
.01\,\boldsymbol{\nabla}_t,\\
\mathbf{p}_{t+1}
&=
\operatorname{SR}_{\mathrm{bf16}}
\left(
(1-\eta_g\lambda_g)\mathbf{p}_t
-
\eta_g\mathbf{u}_t^g
\right).
\end{aligned}
\label{eq:mal}
\end{equation}
Every update is formed in FP32 and rounded once on its owner before
synchronization.
For the positive-threshold Lion group,
$\mathbf{p}\leftarrow\max(10^{-4},\mathbf{p})$
preserves the admissible firing boundary.
The targeted failure is coordinated rather than scalar:
synaptic effective rank, neuron-parameter variation,
firing-pattern rank, and selected-depth mass contract together even
when loss alone does not expose which subsystem collapsed.
Section~\ref{sec:optimizer-stability} therefore compares MAL with
matched Adam/AdamW controls and removes one routing or numerical
component at a time, directly testing the optimization-stability
requirement.

\subsection{Scoped Hardware Realization}
\label{sec:hardware-method}

Finally, we describe how the mathematical forward path is realized in
hardware.
The mapping changes the execution of eligible fixed-threshold
operations but does not modify the model function.

\noindent\textbf{Exact-execution boundary.}
Thresholded activity is not sufficient to make a recurrent operation
add-only because an input-conditioned threshold changes the event
payload at runtime.
Only a fixed threshold permits the weight--payload product to be
precomputed without altering arithmetic, while dynamic thresholds
must retain multiplication.
Tables~\ref{tab:vhdl-scaling}--\ref{tab:fpga-deployment} evaluate the
resulting scoped datapath through bit-exact simulation,
compute-resource-controlled VHDL accounting, and physical-board
measurement.

\noindent\looseness=-1 \textbf{Path-specific hardware execution.}
Software and RTL preserve predict-before-execute readout and
selected-state carry, while fixed thresholds yield the exact
add-only path
\begin{equation}
\mathbf{P}_{ij}
=
\operatorname{ExactProduct}
\left(
\mathbf{W}_{ij}^{\mathrm{bf16}},
\theta_j^{\mathrm{bf16}}
\right),
\qquad
y_i
=
\sum_{j:s_j=1}
\mathbf{P}_{ij}.
\label{eq:addonly}
\end{equation}
Active events index $\mathbf{P}_{ij}$ without re-rounding
$\mathbf{W}\boldsymbol{\theta}$.
Fixed-input PLIF and merged gate/up paths use this identity, traverse
shared state once, and reuse active support in the down projection.
Bank-order coalescing groups direction-local events sharing a
destination without merging their states.
Output-stationary accumulation retains partial sums, while
hierarchical zero and tile gating suppress inactive traffic.
Bit-exactness preserves source event order or uses an exact
accumulator matching software.
Input-conditioned thresholds and the remaining dense operators retain
their original arithmetic, limiting Eq.~\eqref{eq:addonly} to
fixed-threshold subpaths.

\endgroup

\section{Experiments}
\setcounter{topnumber}{2}
\setcounter{bottomnumber}{2}
\setcounter{totalnumber}{4}
\renewcommand{\topfraction}{0.94}
\renewcommand{\bottomfraction}{0.85}
\renewcommand{\textfraction}{0.05}
\renewcommand{\floatpagefraction}{0.85}
\setlength{\floatsep}{0.38em plus 0.08em minus 0.08em}
\setlength{\textfloatsep}{0.50em plus 0.10em minus 0.08em}
\setlength{\intextsep}{0.45em plus 0.08em minus 0.08em}
\captionsetup[figure]{skip=2pt}
\captionsetup[table]{skip=2pt}

\subsection{Experimental Protocol}

We evaluate the 576.18M-parameter tower against the unchanged original under one parameter-matched two-stage protocol with stage-specific supervision and metrics.
Table~\ref{tab:contract} separates the stages: Stage 1 trains only a 387M 2D tower against frozen SigLIP2-SO400M visual features, whereas Stage 2 trains only the converted image / short-frame-pair tower and projector through a frozen Qwen receiver with the fixed online multi-level objective detailed in Supplementary Sec.~C.
\begin{table}[!htbp]
    \centering
    \small
    \begin{tabular}{lcc}
        \toprule
        Contract & Stage 1 & Stage 2 \\
        \midrule
        Objective & SigLIP2 feature KD & Joint online fitting \\
        Trainable tower & 387M 2D & 576.18M 3D \\
        Grid & 2D & 3D \\
        Input & $384^2$ & $2{\times}H{\times}W$ \\
        Patch/tubelet & $16^2$ & $2{\times}16^2$ \\
        Depth / width & 27 / 384 & 27 / 384 \\
        FFN width & 1435 & 1435 \\
        Direction banks & 4 independent & 6 independent \\
        $K_{\max}$ & 4 & 4 \\
        Updates & 10,000 & 250,000 \\
        \bottomrule
    \end{tabular}
    \caption{\textbf{Fixed architecture-instantiation contract.}}
    \label{tab:contract}
\end{table}
Supplementary Sec.~C reports both fitting trajectories, the complete direction diagnostics, implementation semantics, and matched controls; the first main experiment isolates whether stable fitting depends on the parameter-semantic optimizer rather than the shared supervision protocol.

\subsection{Main Result: Receiver Compatibility and $K_{\max}$ Trade-off}
\label{sec:main-result}

Under the frozen receiver, the parameter-matched tower retains most of the original tower's quality across all five Stage-2 benchmarks.
Table~\ref{tab:absolute} reports absolute benchmark scores against the original Qwen visual module at matched parameter budget under benchmark-native metrics; because those metrics differ in scale and definition, raw $\Delta$ points across rows are not directly comparable and the reported mean is the within-benchmark retention ratio.
Per-task retention ranges from \numslot{92.2\%} (OCRBench, fine-grained OCR) to \numslot{98.1\%} (SQA-IMG), with a mean of \numslot{95.7\%} across 576.18M vs.\ 576.39M parameters and with receiver parameters, prompts, decoding, and benchmark splits held fixed.
\begin{table}[!htbp]
    \centering
    \small
    \setlength{\tabcolsep}{3pt}
    \resizebox{\linewidth}{!}{  
    \begin{tabular}{llcccc}
        \toprule
        Benchmark & Metric & Orig. & \model{} & $\Delta$ & Ret. \\
        \midrule
        ChartQA  & relaxed acc.\ (5\%)   & 86.2 & 82.7 & $-3.5$ & 95.9\% \\
        AI2D     & multiple-choice acc.  & 87.6 & 84.8 & $-2.8$ & 96.8\% \\
        OCRBench & aggregate ($/10$)     & 82.5 & 76.1 & $-6.4$ & 92.2\% \\
        DocVQA   & ANLS                  & 92.1 & 87.7 & $-4.4$ & 95.2\% \\
        SQA-IMG  & multiple-choice acc.  & 89.8 & 88.1 & $-1.7$ & 98.1\% \\
        \addlinespace[2pt]
        Mean retention & --- & --- & --- & --- & \textbf{95.7\%} \\
        \bottomrule
    \end{tabular}
    }
    \caption{\textbf{Stage-2 benchmark scores.}}
    \label{tab:absolute}
\end{table}

\looseness=-1 The recurrent cap $K_{\max}$ traces a controllable quality/throughput frontier (Table~\ref{tab:kthroughput}); the sweep uses the same MAL optimizer, receiver, and evaluation as Table~\ref{tab:absolute} and reports throughput measured on the visual-tower path used in Section~\ref{sec:hardware}.
Increasing the cap from $K_{\max}{=}1$ to $K_{\max}{=}4$, while jointly expanding the selector's available readout range, moves mean benchmark quality from \numslot{92.8\%} to \numslot{95.7\%} and relative visual-token throughput from \numslot{100\%} to \numslot{57\%}; because capacity and adaptive range change together, this characterizes a system-level trade-off rather than isolating learned frame selection from raw recurrent capacity.
\begin{table}[!htbp]
    \centering
    \small
    \setlength{\tabcolsep}{4pt}
    \begin{tabular}{lcccc}
        \toprule
        $K_{\max}$ & 1 & 2 & 3 & 4 \\
        \midrule
        Mean retention (\%) & 92.8 & 94.2 & 95.0 & \textbf{95.7} \\
        Rel.\ visual-token throughput (\%) & \textbf{100} & 79 & 66 & 57 \\
        \bottomrule
    \end{tabular}
    \caption{\textbf{$K_{\max}$ quality/throughput frontier.}}
    \label{tab:kthroughput}
\end{table}
The throughput axis attributes the $1.75\times$ gain to lowering $K_{\max}$, not to learned token-adaptive selection: an always-last $K_{\max}{=}4$ control on the same measurement path would be required to identify any adaptivity-specific throughput benefit.
The paper distinguishes three quantities that should not be conflated: the selected readout depth $\bar{k}^*{=}(1/N)\sum_i k_i^*$; the active prefix depth $K_a^r{=}\max_{i,d}k^{r*}_{i,d}$ (the recurrence is evaluated up to $K_a^r$ for the scheduled group); and the actually computed recurrent updates, which depend on batching, masking, and scheduling and are not equal to $\bar{k}^*$ unless per-token grouping physically avoids computation beyond $k_i^*$.
Paired with the operational inference rule (Eq.~\eqref{eq:dynamick}) that gathers each token's chosen frame within $K_a^r$, this establishes that depth prediction is a per-token \emph{readout} mechanism, not a hard per-token early exit.

\subsection{Fitting Stability: Optimizer Analysis}
\label{sec:optimizer-stability}

\begin{figure}[!htbp]
    \centering
    \includegraphics[width=\linewidth]{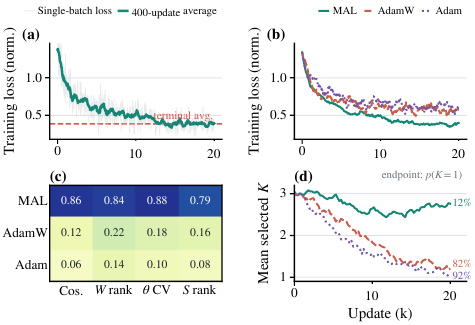}
    \caption{\textbf{Matched optimization and coordinated-collapse diagnostics.}}
    \label{fig:optimizer}
\end{figure}

MAL remains trainable and recovers selected depth after an initial contraction, whereas matched Adam and AdamW controls undergo coordinated synaptic, neuronal, firing-pattern, and selected-depth collapse.
Figure~\ref{fig:optimizer} juxtaposes the accepted 250k loss trace with matched 20k controls: MAL recovers mean $K$ from 2.47 to 2.76, whereas AdamW/Adam contract to 1.21/1.09 even though AdamW still reaches \numslot{1.240} normalized loss.
The complete MAL partition alone preserves selected depth while continuing to reduce loss; every partial update rule contracts toward $K=1$.
\begin{figure}[!htbp]
    \centering
    \includegraphics[width=0.40\textwidth]{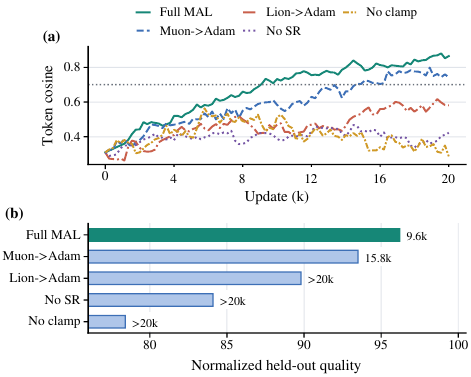}
    \caption{\textbf{Parameter-semantic optimizer component ablations.}}
    \label{fig:optimizer-ablation}
\end{figure}
At 20k updates, Figure~\ref{fig:optimizer-ablation} reports loss/$K$ of \numslot{1.145}/\numslot{2.76} for Full MAL versus \numslot{1.230}/\numslot{1.37} for the strongest partial variant; the remaining controls end at $K=\numslot{1.02--1.25}$.
Under the evaluated architecture and training protocol, uniform Adam and AdamW exhibit coordinated degradation across receiver quality, representation rank, and firing behavior, and MAL avoids this observed failure; we position MAL as an effective fitting strategy for the proposed heterogeneous spiking tower rather than as a general optimizer contribution.

\subsection{Architecture Early-Fit Controls}
\label{sec:arch-controls}

To examine how the proposed design influences optimization under a controlled initial training budget, we train partial variants for 20k updates using the same MAL optimizer, seeds, data prefix, and frozen receiver as the accepted run; only the named architectural component is changed (Table~\ref{tab:arch-early-fit}).
These are matched early-fit separability results, not converged-endpoint necessity: the ``Full architecture'' row is the exact 20k prefix of the accepted 250k trajectory whose endpoint appears in Table~\ref{tab:absolute}, and removing any single component weakens early fitting under the evaluated protocol.
The measured Stage-1 four-bank audit and 256-image, Stage-2 step-30k six-bank audit yield mean off-diagonal CKA of \numslot{0.323} and \numslot{0.487}, respectively, indicating complementary rather than duplicated direction-bank representations (scope in Supplementary Sec.~C).
\begin{table}[!htbp]
    \centering
    \small
    \setlength{\tabcolsep}{5pt}
    \begin{tabular}{lcc}
        \toprule
        Variant & 20k loss $\downarrow$ & 20k Ret.\ (\%) $\uparrow$ \\
        \midrule
        Full architecture             & \textbf{1.145} & \textbf{95.7} \\
        Shared direction parameters   &          1.530 &          93.4 \\
        Learned direction fusion      &          1.230 &          95.0 \\
        Mean token pooling            &          1.550 &          94.4 \\
        Local kernel${=}1$            &          1.470 &          94.1 \\
        \bottomrule
    \end{tabular}
    \caption{\textbf{Architecture early-fit controls.}}
    \label{tab:arch-early-fit}
\end{table}

\subsection{What Does the Learned Readout Select?}
\label{sec:dynamics}

The learned selector exhibits non-uniform, input-dependent readout patterns without any difficulty supervision.
\begin{figure}[!htbp]
    \centering
    \includegraphics[width=0.40\textwidth]{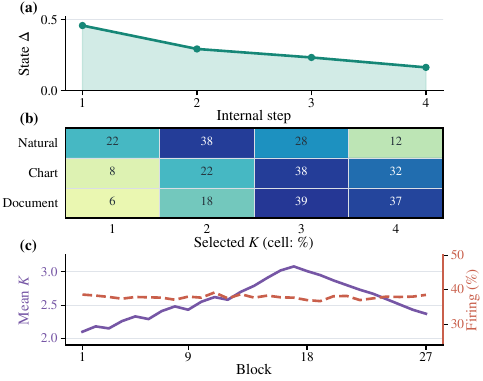}
    \caption{\textbf{Selected readout depth and firing activity.} Content-class depth histograms and block-wise summaries across 4{,}096 held-out inputs; State $\Delta$ is the relative per-step state change.}
    \label{fig:dynamics}
\end{figure}
Across \numslot{4{,}096} held-out inputs, Figure~\ref{fig:dynamics} shows mean selected depth shifting from \numslot{2.30} on natural images to \numslot{2.94}/\numslot{3.07} on charts/documents, with the deepest readout concentrated in intermediate blocks and lower depth at both ends; firing varies only weakly in the opposite direction ($r{=}{-}\numslot{0.28}$), without implying causality.

\subsection{Hardware Realization}
\label{sec:hardware}

\noindent\textbf{Context scaling (VHDL).}
Table~\ref{tab:vhdl-scaling} reports simulated cycle and operation-energy proxies across contexts $2{,}048$--$65{,}536$ for parameter-matched Transformer, Mamba, and NeuronSpark visual-tower implementations; every implementation matches its software reference under matched checkpoint, input, reset, and token order.
Within the evaluated fixed-point execution boundary, NeuronSpark reduces cycles by \numslot{96.3--98.8\%} and the energy proxy by \numslot{90.1--96.7\%} vs.\ Transformer across the sweep, and by \numslot{87.6\%}/\numslot{67.0\%} vs.\ Mamba; the advantage grows with context length.
The five image-VQA benchmarks in Table~\ref{tab:absolute} produce $576$--$1{,}344$ visual tokens per sample at Stage-2 resolution (patch/tubelet grid over 384--588\,px sides after adaptive resizing; $2{,}304$--$5{,}376$ when counted over $K_{\max}{=}4$ recurrent frames), so the $2{,}048$ column exceeds the workload operating point and longer contexts probe growth rather than any observed benchmark.
Mamba serves as the closest published efficient recurrent visual baseline whose execution is auditable on the same synthesized datapath; this comparison is compute-resource-controlled at the visual-tower boundary but is not a trained-receiver-quality benchmark.
\begin{table}[!htbp]
    \centering
    \scriptsize
    \setlength{\tabcolsep}{3pt}
    \begin{tabular}{lrrrrr}
        \toprule
        Context           & 2{,}048 & 8{,}192 & 16{,}384 & 32{,}768 & 65{,}536 \\
        \midrule
        \multicolumn{6}{l}{\emph{Cycles (M)}} \\
        Transformer       &  42.24 & 201.85 &  491.40 & 1{,}333.54 & 4{,}070.08 \\
        Mamba             &  12.66 &  50.64 &  101.29 &    202.57 &    405.14 \\
        NeuronSpark       & \textbf{1.57} & \textbf{6.29} & \textbf{12.58} & \textbf{25.16} & \textbf{50.31} \\
        \midrule
        \multicolumn{6}{l}{\emph{Energy proxy (T units)}} \\
        Transformer       &   2.77 &  13.23 &   32.20 &     87.40 &    266.74 \\
        Mamba             &   0.83 &   3.32 &    6.64 &     13.28 &     26.55 \\
        NeuronSpark       & \textbf{0.27} & \textbf{1.10} & \textbf{2.19} & \textbf{4.38} & \textbf{8.76} \\
        \bottomrule
    \end{tabular}
    \caption{\textbf{VHDL context-scaling ledger.}}
    \label{tab:vhdl-scaling}
\end{table}

\noindent\textbf{Hardware-optimization ablation.}
Table~\ref{tab:hw-ablation} reports geometric-mean overhead relative to the complete NeuronSpark datapath across contexts $2{,}048$--$65{,}536$ when each hardware specialization is removed; all 25 GHDL/NVC pairs preserve output and state exactly, and different specializations dominate different resources -- removing add-only execution costs energy ($+168\%$), removing zero gating costs cycles ($+71\%$), and removing locality costs state traffic ($+447\%$).
\begin{table}[!htbp]
    \centering
    \small
    \setlength{\tabcolsep}{4pt}
    \begin{tabular}{lrrrr}
        \toprule
        Removed & Cyc.\ $\uparrow$ & Tog.\ $\uparrow$ & State $\uparrow$ & En.\ $\uparrow$ \\
        \midrule
        Add-only exec.\  & $+15\%$ & $+8\%$ & $-$ & \textbf{$+168\%$} \\
        Merged gate/up   & $+5\%$  & $+8\%$ & $-$ & $+1\%$ \\
        Zero gating      & \textbf{$+71\%$} & $+13\%$ & $-$ & $+38\%$ \\
        Locality         & $+3\%$  & $+34\%$ & \textbf{$+447\%$} & $+4\%$ \\
        \bottomrule
    \end{tabular}
    \caption{\textbf{Bit-exact hardware-optimization ablations.}}
    \label{tab:hw-ablation}
\end{table}

\noindent\textbf{Physical FPGA deployment (case study).}
Table~\ref{tab:fpga-deployment} reports the same-board ALINX~VD100 deployment under a fixed BF16 protocol with a two-token visual input, four output visual tokens, and five identical-prompt runs 20\,s apart (variance ${<}1\%$).
The VHDL ledger in Table~\ref{tab:vhdl-scaling} remains the primary hardware evidence.
\begin{table}[!htbp]
    \centering
    \small
    \setlength{\tabcolsep}{3pt}
    \begin{tabular}{lccc}
        \toprule
        Tower & TTFT (s) $\downarrow$ & TPS $\uparrow$ & Energy $\downarrow$ \\
        \midrule
        Transformer  & 33.613 & 0.053 & 100\% \\
        Mamba        & 32.321 & 0.053 & 87\% \\
        NeuronSpark  & \textbf{3.014} & \textbf{0.659} & \textbf{34\%} \\
        \bottomrule
    \end{tabular}
    \caption{\textbf{Physical FPGA visual-tower deployment.}}
    \label{tab:fpga-deployment}
\end{table}
\FloatBarrier
\setcounter{topnumber}{2}

\section{Conclusion}

Native spiking recurrent architectures have largely been studied in isolated classification settings, leaving their load-bearing role in modern multimodal models unresolved.
We answer this affirmatively for one tightly bounded case: with the language receiver frozen and deployed parameter count matched, a pretrained VLM's visual tower can be replaced by a native spiking recurrent tower without collapsing receiver quality, and the datapath admits bit-exact, path-specific hardware mapping.
The scope discipline is deliberate: freezing the receiver, matching deployed parameters, distinguishing content-adaptive readout from per-token execution, and restricting add-only mapping to fixed-threshold subpaths turn an otherwise incommensurable systems comparison into a controlled replacement study with explicit gaps.
Under this discipline, direction-local selective recurrence, prefix-bounded recurrent-frame readout, module-semantic parameter--optimizer routing, and path-specific hardware mapping form the integrated system whose feasibility we establish, rather than separately validated mechanisms.

\clearpage
\section*{Acknowledgments}
This work was enabled by computational resources provided by Beijing Paratera Technology Co., Ltd.\ (Paratera). We thank Paratera for its HPC and AI cloud platforms and technical support.

\vspace{-4pt}
\setlength{\bibsep}{-0.8pt}
\bibliography{references}

\appendix
\setcounter{secnumdepth}{1}
\twocolumn[
\begin{center}
{\LARGE\bfseries Supplementary Material for \model: Parameter-Matched Spiking Visual Towers for Frozen Multimodal Models\par}
\vspace{0.10em}
\end{center}
\vspace{0.20em}
]

\section{FPGA Platform and Device Specification}
\label{sec:vd100-ve2302}

The physical evaluation platform is an ALINX VD100 development board, which combines an ALINX V100 system-on-module with a baseboard; the module carries an AMD Versal AI Edge VE2302 adaptive SoC, part number XCVE2302-SFVA784-1LP-E-S (hereafter, the FPGA)~\citep{alinx2024vd100}.
Table~\ref{tab:board-identity} records board-level memory and interfaces, whereas Table~\ref{tab:ve2302-resources} reports resources belonging to the programmable device itself.
This separation distinguishes the complete development board from its programmable compute device.

\begin{table}[t]
    \centering
    \scriptsize
    \setlength{\tabcolsep}{2pt}
    \renewcommand{\arraystretch}{0.92}
    \begin{tabular}{>{\raggedright\arraybackslash}p{0.27\columnwidth}>{\raggedright\arraybackslash}p{0.65\columnwidth}}
        \toprule
        Platform item & Configuration \\
        \midrule
        Board / SoM & ALINX VD100 / ALINX V100 \\
        Adaptive SoC & AMD Versal AI Edge XCVE2302-SFVA784-1LP-E-S \\
        Memory / storage & 4\,GB DDR4, 64-bit bus, up to 3200\,Mbps; 8\,GB eMMC; 512\,Mbit QSPI \\
        Baseboard interfaces & Two SFP+ ports, two Ethernet ports, two MIPI ports, USB~2.0, UART, and PCIe~4.0~$\times4$ \\
        \bottomrule
    \end{tabular}
    \vspace{-0.33em}
    \caption{\textbf{Measured FPGA platform.}}
    \label{tab:board-identity}
    \vspace{-0.35em}
\end{table}

The FPGA resource envelope in Table~\ref{tab:ve2302-resources} follows AMD Product Selection Guide XMP464, Version~1.14~\citep{amd2026xmp464}.
Memory capacities retain the vendor's megabit unit (Mb); in particular, total PL memory is the sum of distributed RAM, block RAM, UltraRAM, and accelerator RAM and therefore excludes the separately reported AI Engine memories.

\begin{table}[t]
    \centering
    \scriptsize
    \setlength{\tabcolsep}{2pt}
    \renewcommand{\arraystretch}{0.88}
    \begin{tabular}{>{\raggedright\arraybackslash}p{0.21\columnwidth}>{\raggedright\arraybackslash}p{0.71\columnwidth}}
        \toprule
        Resource group & FPGA maximum value or configuration \\
        \midrule
        AI Engine & 34 AIE-ML tiles; 0 AIE tiles; 17\,Mb data memory; 68\,Mb shared memory \\
        Programmable logic & 328,720 logic cells; 150,272 LUTs; 464 DSPs; 4.6\,Mb distributed RAM \\
        Memory / DDR & 5.4\,Mb block RAM; 43.6\,Mb UltraRAM; 32\,Mb accelerator RAM; 85.6\,Mb total PL memory; one 64-bit DDR controller \\
        Processing system & Dual A72: 48/32\,KB L1, 1\,MB L2 ECC; dual R5F: 32/32\,KB L1, 256\,KB TCM ECC; 256\,KB OCM ECC \\
        Connectivity / IP & Eth $\times2$; UART $\times2$; CAN-FD $\times2$; USB~2.0; SPI $\times2$; I2C $\times2$; GTY/GTYP 0/8; PL PCIe Gen4 $\times8$; 40G MAC $\times1$ \\
        Platform & No video decoder; platform-management controller \\
        \bottomrule
    \end{tabular}
    \caption{\textbf{FPGA device resources.}}
    \label{tab:ve2302-resources}
    \vspace{-0.35em}
\end{table}

The short-context timing row in the main paper uses a fixed same-board protocol with BF16 arithmetic, a two-token visual input, four output visual tokens, and disabled tracing; visual-token TPS remains context-length dependent.
The measured energy boundary includes only the state movement and I/O performed by the visual tower, excludes the shared language backbone, and is not inferred from either the resource inventory above or the VHDL switching proxy reported later.

\section{Path-Specific Hardware Realization}
\label{sec:hardware-realization}

The hardware realization preserves the trained arithmetic and state contract of the software tower; it changes scheduling and storage without replacing the recurrence by a binary approximation.
Each spatial or spatiotemporal scan order owns separate parameters and membrane state, so one direction can be validated before the four 2D or six 3D banks are replicated or scheduled.
We first state the exact fixed-member and directional forward contracts, then delimit the add-only subpaths and dataflow optimizations.

\subsection{Fixed-Member Derivation}

Main-paper Proposition~1 identifies one exact fixed-parameter member of the selective recurrence rather than claiming recovery of every fixed-PLIF parameterization.
Setting $W_{\beta}=W_{\alpha}=W_{\theta}=0$ gives
\begin{equation}
\begin{aligned}
\beta&=\operatorname{sigmoid}(0)=\tfrac12,
&\alpha&=\operatorname{softplus}(0)=\log 2,\\
\theta&=\theta_{\min}.
\end{aligned}
\label{eq:supp-fixed-member}
\end{equation}
For a target current $x=Aa$, the substitution $W_I=(2\log2)^{-1}A$ yields $\alpha W_Ia=(1-\beta)x$; the selective update therefore equals the fixed-PLIF update at $\bar\beta=\tfrac12$ and $\bar\theta=\theta_{\min}$.
When no threshold event occurs, the same substitution leaves a diagonal LTI recurrence, which is the precise special-case scope used in the main paper.

\subsection{Directional Forward and State Contract}

For direction $d$ and sublayer $r\in\{\mathrm{blk},\mathrm{ffn}\}$, the depth predictor produces $k^{r*}_{i,d}\in\{1,\ldots,K_{\max}\}$ before recurrent execution.
Training materializes all $K_{\max}$ candidates for hard-forward, soft-backward Gumbel selection, whereas inference materializes only the longest prefix required by the active stream:
\begin{equation}
K_a^r=
\begin{cases}
K_{\max}, & \text{training},\\
\max_{i,d}k^{r*}_{i,d}, & \text{inference}.
\end{cases}
\label{eq:supp-active-depth}
\end{equation}
Given direction-local token stream $H_d$, each sublayer repeats the normalized stream across $K_a^r$ internal frames, applies its fixed input PLIF and recurrent core $\mathcal{C}_{r,d}$, and gathers each token's selected output frame:
\begin{equation}
\begin{aligned}
Z_{r,d}&=\operatorname{PLIF}^{\mathrm{fix}}_{r,d}
\left(\operatorname{Repeat}_{K_a^r}(\operatorname{RMSNorm}_r(H_d))\right),\\
A_{r,d}(H_d)&=\operatorname{Sel}_{k^{r*}}[\mathcal{C}_{r,d}(Z_{r,d})],\\
H_d^{(1)}&=H_d+\operatorname{Center}(W_o^{\mathrm{blk}}A_{\mathrm{blk},d}(H_d)),\\
H'_d&=H_d^{(1)}+\operatorname{Center}(W_o^{\mathrm{ffn}}A_{\mathrm{ffn},d}(H_d^{(1)})).
\end{aligned}
\label{eq:supp-direction-layer}
\end{equation}
Here $\operatorname{Center}(z)=z-\operatorname{mean}_c(z)$ acts over channels, so internal-frame expansion does not enlarge the token-level residual stream.
The selected output frame in $A_{r,d}$ enters the output projection; separately, the post-event membrane state at the same index, $v^{r,d}_{i,k^{r*}_{i,d}}$, initializes token $i+1$.
The output frame and carried membrane state therefore share a selection index but are not the same tensor.

Direction count $G$ and internal depth $K$ retain separate semantics: $G=4$ or $6$ selects independent scan-order parameter/state banks, whereas $K$ indexes recurrent integration steps inside each bank.
Stage~1 resets every independent image, while Stage~2 resets only at an image-video episode boundary and carries the selected state across tokens within that episode.
These rules make selected-state sufficiency and predict-before-execute depth operational properties of the implementation rather than statistics reconstructed after inference.

\subsection{Exact Add-Only Subpaths}

Fixed-parameter PLIF releases with threshold-scaled event output expose an exact event-add path for selected downstream projections.
For a fixed threshold $\theta_j$, BF16 weight $W_{ij}$, and spike bit $s_j$, the implementation stores the exact product record
\begin{equation}
P_{ij}=\operatorname{ExactProduct}(W_{ij}^{\mathrm{bf16}},\theta_j^{\mathrm{bf16}}),
\qquad
y_i=\sum_{j:s_j=1}P_{ij}.
\end{equation}
The runtime path therefore performs indexed additions for active events, while preserving the product and accumulation boundary of the source computation instead of rounding $W\theta$ into a new BF16 weight.
Table~\ref{tab:hardware-boundaries} states exactly where this transformation applies and where dynamic or dense arithmetic remains necessary.

\begin{table}[t]
    \centering
    \scriptsize
    \setlength{\tabcolsep}{2pt}
    \renewcommand{\arraystretch}{0.92}
    \begin{tabular}{>{\raggedright\arraybackslash}p{0.36\columnwidth}>{\raggedright\arraybackslash}p{0.56\columnwidth}}
        \toprule
        Computation boundary & Hardware form and exactness condition \\
        \midrule
        Fixed input-PLIF $\rightarrow$ selective projections & Precomputed products plus active-event additions; original BF16 operands and source accumulation order retained \\
        Fixed input-PLIF $\rightarrow$ FFN gate/up & One merged recurrence then logical split; same selected frame and carried state \\
        Merged gate/up $\rightarrow$ down projection & Shared active support and add-only accumulation; issue only active merged-source records \\
        Input-conditioned selective release & Runtime payload--weight processing; event carries index and dynamic threshold \\
        Normalization, local convolution, outer projections, residual ConvFFN & Explicit dense operators; no add-only claim \\
        \bottomrule
    \end{tabular}
    \caption{\textbf{Hardware arithmetic boundaries.}}
    \label{tab:hardware-boundaries}
    \vspace{-0.35em}
\end{table}

\subsection{Event and Memory Dataflow}

The RTL dataflow combines active-event dispatch with bank-order coalescing so that direction-local events sharing a destination region can be scheduled together without merging their recurrent states.
Output-stationary accumulation retains partial sums near the destination rows, while hierarchical zero and tile gating suppresses work for inactive sources before downstream reads and writes are issued.
The merged gate/up recurrence removes duplicate state traversal before the two FFN branches are separated, and the shared active support is reused by the down projection.
These optimizations change traffic and scheduling but not the order-sensitive recurrence: every accepted VHDL and FPGA run either preserves the source event order or uses an exact accumulator whose result matches the software boundary.
Consequently, ``add-only'' describes the verified fixed-threshold subpaths in Table~\ref{tab:hardware-boundaries}, not the complete visual tower.

\section{Evaluation Artifacts and Measurement Protocol}
\label{sec:evaluation-protocol}

The quality and systems results use separate evidence records so that a simulated proxy cannot be presented as a physical-board measurement.
Stage-1 rows are taken from accepted feature-distillation checkpoints, held-out rows from official evaluation manifests, and architecture and optimizer controls from matched data, receiver, decoding, and checkpoint budgets.
Each record contains the source revision, configuration hash, checkpoint hash, dataset split, sample count, prompt template, decoding arguments, and exact metric implementation; the overlap audit labels training-alignment splits separately and requires zero normalized-identity overlap only for rows reported as held out.
Hardware records additionally preserve the synthesized DUT boundary, test-vector and VCD hashes, accepted case count, measured cycle window, excluded signals and preload interval, counter definitions, and physical-board meter log.

\subsection{Formal-Claim Audit}

The numbered statements in the main paper have different evidential roles: Proposition~1 is established by exact substitution, whereas Assumptions~1--3 delimit properties tested under the reported checkpoints and inputs.
Table~\ref{tab:formal-claim-audit} maps each statement to its implementation invariant and evidence, preventing scoped empirical adequacy from being read as a global proof.

\begin{table}[!htbp]
    \centering
    \scriptsize
    \setlength{\tabcolsep}{1.8pt}
    \renewcommand{\arraystretch}{0.91}
    \begin{tabular}{>{\raggedright\arraybackslash}p{0.21\columnwidth}>{\raggedright\arraybackslash}p{0.34\columnwidth}>{\raggedright\arraybackslash}p{0.36\columnwidth}}
        \toprule
        Statement & Implementation invariant & Evidence boundary \\
        \midrule
        Proposition 1 & Fixed-member substitution in Eq.~\eqref{eq:supp-fixed-member} & Exact algebra under the stated substitution \\
        Assumption 1 & Output frame and membrane carry use the same selected index & Frozen-receiver quality and selected-state traces \\
        Assumption 2 & $K_{\max}=4$ with predict-before-execute selection & Matched $K_{\max}$ control and hard-$K$ histograms \\
        Assumption 3 & Independent 4-way 2D and 6-way 3D scan banks & Held-out quality and direction-bank CKA \\
        Remark 1 & $G$ chooses banks; $K$ chooses recurrent steps & Parameter/state ownership and separate $G$/$K$ diagnostics \\
        \bottomrule
    \end{tabular}
    \caption{\textbf{Formal statements and their evidence boundaries.}}
    \label{tab:formal-claim-audit}
    \vspace{-0.35em}
\end{table}

\subsection{Deployed Parameter Accounting}

The matched replacement budget includes every visual-tower and projector parameter executed at inference.
Table~\ref{tab:replacement-parameters} separates those components from the Stage-1 representation-alignment tower, which is not deployed in the final receiver path.

\begin{table}[!htbp]
    \centering
    \small
    \setlength{\tabcolsep}{3pt}
    \renewcommand{\arraystretch}{0.94}
    \begin{tabular}{lr}
        \toprule
        Component & Parameters \\
        \midrule
        SigLIP2-SO400M visual teacher & 428,256,704 \\
        Stage-1 \model{} 2D tower & 387,137,475 \\
        Original Qwen3-VL visual module & 576,388,336 \\
        Stage-2 \model{} 3D tower & 561,679,101 \\
        Stage-2 projector & 14,500,864 \\
        Stage-2 replacement total & 576,179,965 \\
        \bottomrule
    \end{tabular}
    \caption{\textbf{Deployed replacement parameter accounting.}}
    \label{tab:replacement-parameters}
\end{table}

\subsection{Fixed Training-Protocol Scope}

All reported architecture variants use the same two-stage protocol described in the main paper, including the data order, adaptive-resolution processor and pixel budget, loss weights, parameter-semantic optimizer, learning-rate schedule, frozen receiver, and decoding settings.
The protocol combines established answer supervision, candidate discrimination, feature, relation, and output distillation objectives solely to instantiate the replacement tower; the paper does not compare alternative supervision recipes or claim that this two-stage schedule is optimal.
The accepted Stage-2 run continues for 250,000 updates, whereas architecture and optimizer controls share its exact first 20,000-update schedule and data prefix and change only the named architecture or update-rule component.

\subsection{Two-Stage Fitting Method}

\noindent\textbf{Stage 1: 2D feature alignment.}
Stage 1 trains the 2D student on the first 80 GPIC training shards~\citep{chandrasegaran2026gpic} with a frozen SigLIP2-SO400M teacher at 384-pixel resolution.
Let $z^p$, $Z$, and $\{H_m\}$ denote pooled, final-token, and selected intermediate features after learned dimensional adapters; subscripts $\mathrm{n}$ and $\mathrm{s}$ identify the NeuronSpark student and SigLIP2 teacher.
The fixed representation objective is
\begin{equation}
\begin{aligned}
    \mathcal{L}_{2D}
    ={}&\left(1-\cos(z^p_{\mathrm{n}},z^p_{\mathrm{s}})\right)
    + \| \widehat{Z}_{\mathrm{n}}-\widehat{Z}_{\mathrm{s}}\|_2^2 \\
    &+0.25\,\frac{1}{M}\sum_{m=1}^{M}
      \|\widehat{H}_{\mathrm{n},m}-\widehat{H}_{\mathrm{s},m}\|_2^2\\
    &+0.1\,\|G_{\mathrm{n}}-G_{\mathrm{s}}\|_2^2,
\end{aligned}
\label{eq:supp-stage1}
\end{equation}
where hats denote $L_2$ normalization and $G=\widehat{z}^{p}(\widehat{z}^{p})^\top$ is the cross-sample cosine-similarity matrix.
Token and hidden sequences are resized only to establish loss correspondences, and all dimensional adapters are discarded after training.

\noindent\textbf{Stage 2: receiver-conditioned online fitting.}
The deterministic conversion audited in Section~\ref{sec:conversion-audit} initializes the 3D tower before Stage 2.
For image $x$ and answer sequence $y$, the student and teacher branches are
\begin{equation}
\begin{aligned}
V_{\mathrm n}&=P_{\phi}(E_{\theta}(x)), &
z^{\mathrm n}_{t}&=R_{\psi}(V_{\mathrm n},y_{<t}),\\
V_{\mathrm q}&=E_{\mathrm q}(x), &
z^{\mathrm q}_{t}&=R_{\mathrm q}(V_{\mathrm q},y_{<t}).
\end{aligned}
\label{eq:supp-stage2-forward}
\end{equation}
$E_{\theta}$ and $P_{\phi}$ are the trainable NeuronSpark tower and projector; the Qwen receiver $R_{\psi}$ and the complete teacher $(E_{\mathrm q},R_{\mathrm q})$ are frozen.
Gradients pass through $R_{\psi}$ to the student visual tokens, but only $\theta$ and $\phi$ are updated.
The teacher runs online for every minibatch without an offline cache and returns $V_{\mathrm q}$, answer-position top-64 logits with an aggregate tail bucket, token confidence, and token-accuracy diagnostics.

\noindent\textbf{Task-level answer supervision.}
Let $n_b$ be the number of answer tokens in sample $b$; prompt positions are masked.
Writing $p_{\mathrm n}=\operatorname{softmax}(z^{\mathrm n})$, the token-averaged and sample-balanced answer losses are
\begin{equation}
\begin{aligned}
\mathcal{L}_{\mathrm{tok}}
&=-\frac{1}{\sum_b n_b}\sum_b\sum_{t=1}^{n_b}
  \log p_{\mathrm n}(y_{b,t}\mid x_b,y_{b,<t}),\\
\mathcal{L}_{\mathrm{ans}}
&=-\frac{1}{B}\sum_{b=1}^{B}\frac{1}{n_b}
  \sum_{t=1}^{n_b}\log p_{\mathrm n}(y_{b,t}\mid x_b,y_{b,<t}).
\end{aligned}
\label{eq:supp-stage2-answer}
\end{equation}
Thus $\mathcal{L}_{\mathrm{tok}}$ weights answers by token count, whereas $\mathcal{L}_{\mathrm{ans}}$ gives every sample equal batch weight; the latter remains a differentiable token CE rather than a sequence-level 0--1 objective.
For samples $b\in\mathcal{M}$ with candidate-token set $\mathcal{C}_b$ and correct candidate $c_b^\star$, the first answer position additionally uses
\begin{equation}
\mathcal{L}_{\mathrm{choice}}
=-\frac{1}{|\mathcal{M}|}\sum_{b\in\mathcal{M}}
\log\frac{\exp z^{\mathrm n}_{b,c_b^\star}}
{\sum_{c\in\mathcal{C}_b}\exp z^{\mathrm n}_{b,c}}.
\label{eq:supp-stage2-choice}
\end{equation}

\noindent\textbf{Confidence-weighted output distillation.}
For answer token $i$, teacher confidence and its scale-preserving weight are
\begin{equation}
\begin{aligned}
c_i&=\exp[-\operatorname{CE}(z_i^{\mathrm q},y_i)]
=p_{\mathrm q}(y_i\mid x,y_{<i}),\\
w_i&=\frac{\max(c_i,0.05)}
{N^{-1}\sum_j\max(c_j,0.05)}.
\end{aligned}
\label{eq:supp-stage2-confidence}
\end{equation}
Let $q_i^{\mathrm q}$ and $p_i^{\mathrm n}$ be the normalized 65-way distributions over the teacher's top-64 token indices and one aggregate tail bucket at $\tau=2$.
The confidence-weighted output distillation is
\begin{equation}
\mathcal{L}_{\mathrm{KD}}
=\frac{1}{N}\sum_i w_i
D_{\mathrm{KL}}(q_i^{\mathrm q}\,\|\,p_i^{\mathrm n}).
\label{eq:supp-stage2-kd}
\end{equation}
The confidence floor retains a minimum teacher signal, while mean normalization keeps the average KD weight equal to one.

\noindent\textbf{Visual representation and relation distillation.}
The projected student and teacher visual features have matched shape.
With channel-centered features, their representation loss is
\begin{equation}
\mathcal{L}_{\mathrm{vis}}
=1-\cos(V_{\mathrm n}-\overline V_{\mathrm n},
        V_{\mathrm q}-\overline V_{\mathrm q})
+0.25\left(1-\cos(V_{\mathrm n},V_{\mathrm q})\right).
\label{eq:supp-stage2-visual}
\end{equation}
Here $\overline V$ denotes the per-token channel mean, so the Pearson term matches centered variation and the cosine term retains absolute direction.
Raw visual-feature MSE is logged only as a diagnostic and is not optimized.
For at most 512 row-normalized visual tokens, let
\begin{equation}
S_{\mathrm n}=\frac{\widehat V_{\mathrm n}\widehat V_{\mathrm n}^{\top}}{\tau_v},
\qquad
S_{\mathrm q}=\frac{\widehat V_{\mathrm q}\widehat V_{\mathrm q}^{\top}}{\tau_v},
\qquad \tau_v=2,
\label{eq:supp-stage2-relation-matrix}
\end{equation}
and define the row-wise relation objective
\begin{equation}
\mathcal{L}_{\mathrm{rel}}
=\tau_v^2 D_{\mathrm{KL}}
\!\left(\operatorname{softmax}(S_{\mathrm q})\,\|\,
\operatorname{softmax}(S_{\mathrm n})\right).
\label{eq:supp-stage2-relation}
\end{equation}
This term preserves pairwise visual-token geometry without requiring raw channel-wise equality.

\noindent\textbf{Joint fitting objective.}
The complete fixed Stage-2 objective is
\begin{equation}
\mathcal{L}_{D}
=\mathcal{L}_{\mathrm{tok}}
+\mathcal{L}_{\mathrm{ans}}
+\mathcal{L}_{\mathrm{choice}}
+\mathcal{L}_{\mathrm{KD}}
+\mathcal{L}_{\mathrm{vis}}
+0.1\mathcal{L}_{\mathrm{rel}}.
\label{eq:supp-stage2}
\end{equation}
This joint objective aligns visual representations, receiver distributions, and task supervision simultaneously.
Because confidence weighting, balanced answer CE, and choice CE are enabled together in the accepted run, the paper makes no component-wise attribution among them and treats the complete objective only as the fixed fitting protocol.
Training runs for 250,000 updates on ChartQA, DocVQA, TextVQA, ScienceQA, and VQAv2 from the Cauldron together with FineVision AI2D~\citep{masry2022chartqa,mathew2021docvqa,singh2019textvqa,lu2022scienceqa,goyal2017vqav2,kembhavi2016ai2d}.

\subsection{Fitting Trajectories and Direction Diagnostics}

\begin{figure}[!htbp]
    \centering
    \includegraphics[width=\linewidth]{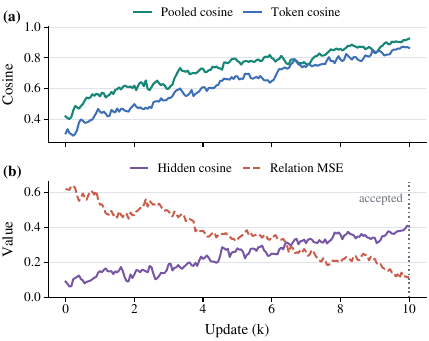}
    \caption{\textbf{Stage-1 representation-alignment trajectories.}}
    \label{fig:supp-stage1}
\end{figure}

The accepted Stage-1 run fits pooled, token-level, intermediate, and relational targets before deterministic 3D conversion.
Figure~\ref{fig:supp-stage1} records the complete trajectory used for that feasibility check rather than treating training speed as a contribution.

\begin{figure}[!htbp]
    \centering
    \includegraphics[width=\linewidth]{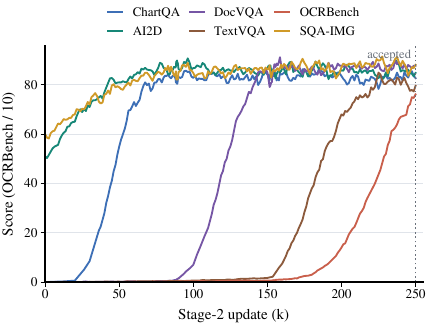}
    \caption{\textbf{Official benchmark progression across Stage-2 checkpoints.}}
    \label{fig:supp-stage2-progress}
\end{figure}

Receiver quality emerges sequentially over the 250,000-update run, with the four delayed rises beginning near 20k, 88k, 154k, and 175k updates.
Figure~\ref{fig:supp-stage2-progress} reports the training-alignment and held-out benchmark progression used to select the main-paper checkpoint.

\subsection{Parameter-Semantic Optimizer and Matched Collapse Protocol}

The complete configuration partitions parameters by their role in the NeuronSpark forward path rather than by tensor rank alone.
This module-aware rule is necessary because banked fixed-PLIF parameters are two-dimensional tensors that a shape-only rule would incorrectly route to Muon.
Table~\ref{tab:optimizer-groups} records the implemented groups and accepted hyperparameters; every BF16 parameter update is formed in FP32 and stochastically rounded once on the owner before synchronization.

\begin{table}[!htbp]
    \centering
    \scriptsize
    \setlength{\tabcolsep}{1.8pt}
    \renewcommand{\arraystretch}{0.92}
    \begin{tabular}{>{\raggedright\arraybackslash}p{0.29\columnwidth}>{\raggedright\arraybackslash}p{0.18\columnwidth}>{\raggedright\arraybackslash}p{0.43\columnwidth}}
        \toprule
        Parameter class & Update & Hyperparameters / constraint \\
        \midrule
        Banked selective/FFN matrices, linear/projector weights, and 2D--4D convolution weights & Muon & $\eta=5{\times}10^{-3}$, $\mu=.95$, $\lambda=.05$, five NS steps \\
        Norm, bias, probe, direction-logit, unsupported 5D kernels & Adam & $\eta=10^{-4}$, $\beta=(.9,.95)$, $\epsilon=10^{-10}$, $\lambda=.05$ \\
        Fixed-input PLIF threshold $v_{\mathrm{th}}$ & Lion & $\eta=10^{-4}$, $\beta=(.9,.99)$, $\lambda=0$, lower bound $10^{-4}$ \\
        Fixed-input PLIF decay logit $w$ & Lion & $\eta=10^{-4}$, $\beta=(.9,.99)$, $\lambda=0$, unconstrained \\
        \bottomrule
    \end{tabular}
    \caption{\textbf{Implemented Muon--Adam--Lion parameter partition.}}
    \label{tab:optimizer-groups}
    \vspace{-0.35em}
\end{table}

Uniform Adam and AdamW controls reuse the same model initialization, first-20k minibatch order, objective weights, BF16 arithmetic, gradient accumulation, schedule, and checkpoint evaluation as the complete configuration.
Each optimizer receives the same number of learning-rate and weight-decay trials and three seeds, and all trials are reported rather than removing collapsed runs.
The component controls retain these settings and change exactly one implemented mechanism: Muon matrix groups use Adam, Lion neuron groups use Adam, BF16 updates use deterministic round-to-nearest, or positive neuron parameters omit their lower-bound projection.

For any matrix $A\in\mathbb{R}^{m\times n}$ with singular values $\{\sigma_i\}$, we report normalized effective rank
$r_{\mathrm{eff}}(A)=\exp(-\sum_i p_i\log p_i)/\min(m,n)$ with $p_i=\sigma_i/\sum_j\sigma_j$.
Synaptic-rank diagnostics average this value over every Muon-eligible projection after flattening bank and convolution dimensions into independent matrices; synaptic-strength diversity is the coefficient of variation of output-row $\ell_2$ norms divided by its initialization value.
Neuron-parameter diversity is the corresponding initialization-normalized coefficient of variation across direction and channel dimensions for $\beta=\operatorname{sigmoid}(w)$ and $v_{\mathrm{th}}$.
Firing-pattern rank applies $r_{\mathrm{eff}}$ to the fixed held-out channel-by-token threshold-scaled event matrix, and the same traces provide the hard-$K$ histogram and mean selected depth under identical reset and token order.

A trial is classified as coordinated collapse only when at least three normalized internal-diversity diagnostics fall below \numslot{0.25} together with either a best-to-final alignment drop above \numslot{0.10} or contraction of mean selected depth below \numslot{1.50}; non-finite loss or gradients are reported separately as divergence.
Component-ablation convergence is summarized jointly by normalized training loss and mean selected depth; loss alone is not used to infer coordinated collapse.
The component controls are classified as depth-collapsed when their 20k mean selected depth approaches the stated $K<1.50$ boundary, with diversity diagnostics distinguishing that failure from ordinary underfitting.
Because data, supervision, architecture, trace inputs, and receiver evaluation remain fixed, these experiments attribute coordinated collapse and convergence differences to the optimizer path without treating the two-stage distillation protocol as an experimental contribution.

\subsection{Direction and Depth Diagnostic Protocol}

The selected-depth analysis freezes the accepted checkpoints and records hard selected depths from the block and FFN predictors over the same \numslot{4,096} held-out inputs.
The direction-bank audit separately records aligned direction tensors immediately before fusion.
The 2D tensors in $\mathbb{R}^{B\times4\times H\times W\times D}$ follow row-forward, column-forward, row-reverse, and column-reverse order; the 3D tensors in $\mathbb{R}^{B\times6\times T\times H\times W\times D}$ follow temporal-, height-, and width-major order followed by their reverses.
For CKA, each direction tensor is averaged over its spatial or spatiotemporal grid into one vector per sample, and the resulting bank matrices are centered over the fixed audit sample without gradients or parameter updates.
For block $\ell$, content class $c$, and selected depth $K^*$, the empirical depth distribution is
\begin{equation}
    \pi_{\ell,c}(k)=\Pr(K^*=k\mid \ell,c),
    \qquad k\in\{1,\ldots,K_{\max}\}.
    \label{eq:supp-depth-distribution}
\end{equation}
For centered direction matrices $X_c$ and $Y_c$, linear centered-kernel alignment and mean off-diagonal bank similarity are
\begin{equation}
\begin{aligned}
    \operatorname{CKA}(X,Y)=
    \frac{\lVert X_c^\top Y_c\rVert_F^2}
    {\lVert X_c^\top X_c\rVert_F\,\lVert Y_c^\top Y_c\rVert_F},\\
    C_\ell=\frac{2}{G(G-1)}\sum_{d<d'}
    \operatorname{CKA}(Y_{\ell,d},Y_{\ell,d'}).
\end{aligned}
\label{eq:supp-direction-cka}
\end{equation}
The measured Stage-1 four-direction matrix has mean off-diagonal CKA 0.323.
The reported Stage-2 six-direction value is the final-block result of a 256-image, fixed-seed component audit at step 30,000; its mean off-diagonal CKA is 0.487.
This diagnostic characterizes direction-bank complementarity at that checkpoint and is not substituted for the 250,000-step endpoint benchmark evaluation.
The matched $K_{\max}$ control changes only the available recurrent-step cap under the fixed fitting protocol and reports receiver quality and executed work; it does not alter the number of direction banks.

\subsection{2D-to-3D Conversion and State-Boundary Audit}
\label{sec:conversion-audit}

The accepted conversion report must strictly load the complete 3D tower and record every same-shaped copy, spatial-kernel inflation, and four-to-six direction-bank transfer.
For a temporal kernel of size two, each inflated slice must match one half of its source 2D kernel within the declared tolerance, the first four direction banks must match their 2D sources, and both temporal banks must match the quantized spatial-bank mean.
Table~\ref{tab:conversion-audit} verifies deterministic conversion.
The separate state-boundary audit resets Stage~1 at every independent image and Stage~2 at every image-video episode, checks selected-state persistence across visual tokens within that episode, and rejects any state carried into the next unrelated example.

\begin{table}[t]
    \centering
    \scriptsize
    \setlength{\tabcolsep}{2pt}
    \renewcommand{\arraystretch}{0.92}
    \begin{tabular}{>{\raggedright\arraybackslash}p{0.50\columnwidth}>{\raggedleft\arraybackslash}p{0.38\columnwidth}}
        \toprule
        Conversion check & Accepted report \\
        \midrule
        Strict 3D state load & pass \\
        Same-shaped tensors copied & \numslot{446} \\
        Spatial kernels inflated & \numslot{55} \\
        Direction banks expanded & \numslot{891} \\
        Maximum spatial-slice error & \numslot{0.00e+00} \\
        Maximum copied-direction error & \numslot{0.00e+00} \\
        Maximum temporal-mean error & \numslot{0.00e+00} \\
        Forward shape check & pass \\
        \bottomrule
    \end{tabular}
    \caption{\textbf{Deterministic 2D-to-3D conversion audit.}}
    \label{tab:conversion-audit}
    \vspace{-0.35em}
\end{table}

\subsection{VHDL Correctness and Cycle Accounting}

The matched VHDL replay confirms that the scoped NeuronSpark visual-tower path preserves the accepted software boundary while requiring fewer cycles and lower operation-energy proxy than the parameter-matched Transformer and Mamba visual towers.
All three implementations receive the same BF16 visual-feature sequence, reset order, and output-token checks at every context length; GHDL and NVC must agree with the software reference and with each other before a run contributes to Table~\ref{tab:supp-vhdl-scaling}. The shared language backbone is neither instantiated nor counted.

\begin{center}
    \centering
    \scriptsize
    \setlength{\tabcolsep}{2.0pt}
    \renewcommand{\arraystretch}{0.88}
    \begin{tabular}{lrrrrr}
        \toprule
        Context & 2,048 & 8,192 & 16,384 & 32,768 & 65,536 \\
        \midrule
        \multicolumn{6}{l}{Energy proxy (T units)} \\
        Transformer & 2.768 & 13.229 & 32.204 & 87.395 & 266.736 \\
        Mamba & 0.830 & 3.319 & 6.638 & 13.276 & 26.551 \\
        NeuronSpark & \textbf{0.274} & \textbf{1.095} & \textbf{2.191} & \textbf{4.382} & \textbf{8.763} \\
        \midrule
        \multicolumn{6}{l}{Cycle proxy (M cycles)} \\
        Transformer & 42.243 & 201.854 & 491.396 & 1333.540 & 4070.075 \\
        Mamba & 12.661 & 50.643 & 101.286 & 202.572 & 405.144 \\
        NeuronSpark & \textbf{1.573} & \textbf{6.289} & \textbf{12.578} & \textbf{25.156} & \textbf{50.312} \\
        \bottomrule
    \end{tabular}
    \captionof{table}{\textbf{Complete VHDL context-scaling ledger.}}
    \label{tab:supp-vhdl-scaling}
    \vspace{-0.35em}
\end{center}

Across contexts 2,048--65,536, NeuronSpark reduces the cycle proxy by \numslot{96.3--98.8\%} relative to Transformer and \numslot{87.6\%} relative to Mamba; its operation-energy proxy is \numslot{90.1--96.7\%} and \numslot{67.0\%} lower, respectively.
These VHDL quantities are simulation accounting proxies rather than routed power or physical joules; the separate board experiment below measures the same visual-tower boundary on hardware.

\subsection{Hardware-Optimization Ablation Controls}

The accepted 5-by-5 sweep evaluates the complete NeuronSpark visual-tower VHDL datapath and four leave-one-optimization-out realizations over contexts 2,048--65,536.
The no-add-only control evaluates the original fixed-threshold products at runtime instead of issuing precomputed product records; the separate-gate/up control schedules the two equivalent halves independently instead of traversing their concatenated recurrence once.
The no-zero-gating control issues operations whose source event is inactive, whereas the no-locality control disables bank-order coalescing and output-stationary retention while preserving operation order and accumulation results.
All 25 GHDL/NVC pairs agree and pass both output- and state-exact gates before their costs are normalized to the complete implementation.
Table~\ref{tab:vhdl-ablation-ledger} reports the direct VHDL accounting quantities and candidate-event-kernel DUT transitions; the latter exclude clock and are not whole-model transition counts.

\begin{table*}[!t]
    \centering
    \small
    \setlength{\tabcolsep}{5.2pt}
    \renewcommand{\arraystretch}{0.92}
    \resizebox{\textwidth}{!}{%
    \begin{tabular}{lrrrrrc}
        \toprule
        Variant & Context & Cycles (M) & DUT trans.$^{\dagger}$ (M) & State (Gbit) & Energy (T) & Exact O/S \\
        \midrule
        Full & 2,048 & 2.497 & 1.968 & 60.465 & 0.274 & T/T \\
        Full & 8,192 & 9.986 & 7.871 & 241.860 & 1.095 & T/T \\
        Full & 16,384 & 19.972 & 15.741 & 483.721 & 2.191 & T/T \\
        Full & 32,768 & 39.944 & 31.482 & 967.441 & 4.382 & T/T \\
        Full & 65,536 & 79.888 & 62.965 & 1,934.883 & 8.763 & T/T \\
        \midrule
        No add & 2,048 & 2.879 & 2.135 & 60.465 & 0.735 & T/T \\
        No add & 8,192 & 11.518 & 8.539 & 241.860 & 2.939 & T/T \\
        No add & 16,384 & 23.036 & 17.078 & 483.721 & 5.878 & T/T \\
        No add & 32,768 & 46.072 & 34.155 & 967.441 & 11.755 & T/T \\
        No add & 65,536 & 92.144 & 68.310 & 1,934.883 & 23.511 & T/T \\
        \midrule
        No G/U & 2,048 & 2.634 & 2.119 & 60.465 & 0.276 & T/T \\
        No G/U & 8,192 & 10.535 & 8.478 & 241.860 & 1.103 & T/T \\
        No G/U & 16,384 & 21.070 & 16.955 & 483.721 & 2.207 & T/T \\
        No G/U & 32,768 & 42.140 & 33.911 & 967.441 & 4.413 & T/T \\
        No G/U & 65,536 & 84.279 & 67.822 & 1,934.883 & 8.826 & T/T \\
        \midrule
        No zero & 2,048 & 4.280 & 2.232 & 60.465 & 0.378 & T/T \\
        No zero & 8,192 & 17.121 & 8.930 & 241.860 & 1.513 & T/T \\
        No zero & 16,384 & 34.243 & 17.860 & 483.721 & 3.026 & T/T \\
        No zero & 32,768 & 68.485 & 35.720 & 967.441 & 6.052 & T/T \\
        No zero & 65,536 & 136.970 & 71.440 & 1,934.883 & 12.103 & T/T \\
        \midrule
        No local & 2,048 & 2.583 & 2.639 & 330.657 & 0.284 & T/T \\
        No local & 8,192 & 10.330 & 10.556 & 1,322.630 & 1.134 & T/T \\
        No local & 16,384 & 20.660 & 21.112 & 2,645.259 & 2.268 & T/T \\
        No local & 32,768 & 41.320 & 42.223 & 5,290.519 & 4.536 & T/T \\
        No local & 65,536 & 82.641 & 84.447 & 10,581.037 & 9.073 & T/T \\
        \bottomrule
    \end{tabular}
    }
    \caption{\textbf{Direct VHDL hardware-optimization ablation ledger.}}
    \label{tab:vhdl-ablation-ledger}
    \vspace{0.15em}
    \parbox{0.96\textwidth}{\footnotesize $^{\dagger}$Candidate-event-kernel VCD data-bit transitions, excluding clock. Exact O/S records the directly verified output/state gates.}
\end{table*}

The five-context geometric-mean overheads relative to the full implementation are 115.340/108.490/100.000/268.295\% without add-only, 105.496/107.714/100.000/100.718\% without merged gate/up, 171.452/113.460/100.000/138.115\% without zero gating, and 103.445/134.118/546.857/103.534\% without locality for cycles, DUT transitions, state traffic, and energy, respectively.
These quantities remain VHDL accounting and kernel activity rather than routed FPGA power or board joules, and this ablation boundary is separate from both the cross-model ledger in Table~\ref{tab:supp-vhdl-scaling} and the physical-board experiment below.

\subsection{Physical FPGA Measurement}

The physical-board comparison fixes BF16 arithmetic, a two-token visual input, four output visual tokens, disabled tracing, and identical visual-tower input/output boundaries for every repeated run.
TTFT is measured from tower-request issue to the first output visual token, visual-token TPS from the subsequent output interval, and energy over the same measured request window including only state movement and I/O inside the visual-tower path; the shared language backbone is excluded.
Table~\ref{tab:measurement-ledger} records the fixed protocol and the numeric fields filled from the accepted raw measurement ledger.

\begin{table}[t]
    \centering
    \scriptsize
    \setlength{\tabcolsep}{2pt}
    \renewcommand{\arraystretch}{0.92}
    \begin{tabular}{>{\raggedright\arraybackslash}p{0.23\columnwidth}>{\raggedright\arraybackslash}p{0.69\columnwidth}}
        \toprule
        Item & Accepted protocol \\
        \midrule
        Arithmetic & BF16; two-token visual input; four output visual tokens; tracing disabled \\
        Repetitions & Five identical-prompt/reset runs per implementation, spaced 20\,s apart; reported values are arithmetic means \\
        Timing & One visual-tower request per run; \texttt{measurement\_valid=1}; run-to-run variance below 1\% \\
        Energy & Matched visual-tower windows with scoped state and I/O; reported values are repeated-run means \\
        Context sweep & Visual-token TPS measured independently at each context length \\
        \bottomrule
    \end{tabular}
    \caption{\textbf{Physical-board measurement ledger.}}
    \label{tab:measurement-ledger}
    \vspace{-0.35em}
\end{table}

The physical implementation reduces Transformer visual-tower TTFT from 33.613 to 3.014 seconds and increases visual-token TPS from 0.053059 to 0.659478, while reducing measured board energy by \numslot{66.0\%} under this protocol.
Against Mamba, it reduces TTFT from 32.321 to 3.014 seconds, raises visual-token TPS from 0.052760 to 0.659478, and reduces measured board energy by \numslot{60.9\%}.
All displayed timing and energy values are arithmetic means over five runs spaced 20\,s apart under identical prompt/reset conditions; the observed run-to-run variance is below 1\%, and every timing record satisfies \texttt{measurement\_valid=1}.
The context-length sweep reports visual-token TPS separately at each measured length rather than treating the short-context value as constant.

\begin{figure}[!t]
    \centering
    \includegraphics[width=\linewidth]{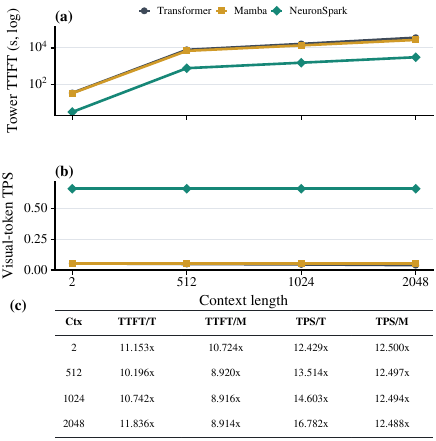}
    \caption{\textbf{Context-length scaling of the visual-tower hardware path.}}
    \label{fig:supp-hardware-scaling}
\end{figure}

Figure~\ref{fig:supp-hardware-scaling} separates the fixed NeuronSpark visual-tower TTFT from its context-dependent output rate while retaining every accepted baseline number.

\vspace{-0.45em}

\end{document}